\documentclass[10pt,twocolumn,letterpaper]{article}

\usepackage[pagenumbers]{cvpr} % To force page numbers, e.g. for an arXiv version

\definecolor{cvprblue}{rgb}{0.21,0.49,0.74}
\usepackage[pagebackref,breaklinks,colorlinks,allcolors=cvprblue]{hyperref}

\def\confName{CVPR}
\def\confYear{2027}

\title{\name: Hybrid Physics–Neural Adjoints for Generalizable Musculoskeletal Motion Imitation}

\author{Pingchuan Ma\thanks{This work was conducted during Pingchuan Ma's internship at Nokia.}\\
Arizona State University\\
Tempe, AZ, US\\
{\tt\small pingchua@asu.edu}
\and
Yifan Li\\
Michigan State University \\
East Lansing, MI, US\\
{\tt\small liyifa11@msu.edu}
\and
Zhi Tu\\
Purdue University \\
West Lafayette, IN, US\\
{\tt\small zhitu@purdue.edu}
\and
Mayank Darbari\\
Nokia \\
Sunnyvale, CA, US\\
{\tt\small mayank.darbari@nokia.com}
\and
Zhen Tan\\
Stevens Institute of Technology \\
Hoboken, NJ, US\\
{\tt\small ztan12@stevens.edu}
\and
Liang Wu\\
Nokia \\
Sunnyvale, CA, US\\
{\tt\small liang.wu@nokia.com}
}

\usepackage[utf8]{inputenc} % allow utf-8 input
\usepackage[T1]{fontenc}    % use 8-bit T1 fonts
\usepackage{pifont}
\usepackage{graphicx}
\usepackage[table,xcdraw]{xcolor}

\usepackage{amssymb}
\usepackage{threeparttable}
\usepackage{multirow}
\usepackage{amsmath}
\usepackage{bm}
\usepackage{float}
\usepackage{amsthm}
\usepackage{soul}
\usepackage{enumitem} % to change indent for itemize
\usepackage{xspace}

\usepackage{multirow}

\usepackage[normalem]{ulem}
\usepackage{soul}
\usepackage{booktabs}

\usepackage{makecell}

\usepackage{tabularx}
\definecolor{citecolor}{RGB}{34,139,34}
\definecolor{mydarkblue}{rgb}{0,0.08,1}
\definecolor{mydarkgreen}{rgb}{0.02,0.6,0.02}
\definecolor{mydarkred}{rgb}{0.8,0.02,0.02}
\definecolor{mydarkorange}{rgb}{0.40,0.2,0.02}
\definecolor{mypurple}{RGB}{111,0,255}
\definecolor{myred}{rgb}{1.0,0.0,0.0}
\definecolor{mygold}{rgb}{0.75,0.6,0.12}
\definecolor{myblue}{rgb}{0,0.2,0.8}
\definecolor{mydarkgray}{rgb}{0.,0.2,0.2}

\definecolor{lightred}{RGB}{255,235,235}
\definecolor{lightgreen}{RGB}{235,255,235}
\definecolor{lightblue}{RGB}{235,235,255}
\definecolor{lightcyan}{RGB}{235,255,255}
\definecolor{lightmagenta}{RGB}{255,235,255}
\definecolor{lightyellow}{RGB}{255,255,235}

\definecolor{qxkcolor}{RGB}{215,235,255}
\definecolor{softmaxcolor}{RGB}{230,235,255}
\definecolor{probxvcolor}{RGB}{255,255,235}

\definecolor{topkcolor}{RGB}{255,235,235}
\definecolor{zecolor}{RGB}{255,255,235}
\definecolor{dynacolor}{RGB}{235,255,255}

\definecolor{reviewcolor}{RGB}{0,0,200}
\theoremstyle{plain}

\theoremstyle{definition}

\newcommand{\squishlist}{
 \begin{list}{$\bullet$}
  { \setlength{\itemsep}{0pt}
     \setlength{\parsep}{3pt}
     \setlength{\topsep}{3pt}
     \setlength{\partopsep}{0pt}
     \setlength{\leftmargin}{1.5em}
     \setlength{\labelwidth}{1em}
     \setlength{\labelsep}{0.5em} } }
     
\newcommand{\squishend}{
  \end{list}  }     
\newcommand{\name}{\texttt{AdjointMimic}\xspace}

\begin{document}
\maketitle
\begin{abstract}
Musculoskeletal humanoids have many muscles actuating far fewer joints, resulting in a high-dimensional, underdetermined control problem that makes efficient and generalizable policy learning challenging.
Learned world models enable efficient first-order optimization through differentiable dynamics predictions. 
However, forward-prediction training does not directly constrain their derivatives, and inaccurate gradients can limit generalization to unseen motions. 
Alternatively, differentiable simulators provide high-fidelity physics-based gradients and improve generalization, but their backward computation is expensive. 
To address both challenges, we propose AdjointMimic, a hybrid physics–neural adjoint method. 
We decompose the position Jacobian into an efficiently computable physical term and a configuration-dependent residual that dominates backward computation, approximating only the latter with a neural network. We retain simulator rollouts and combine the learned residual with physical derivatives for policy training. 
Since the residual contributes to the backward signal through its product with the incoming adjoint, we train it with an adjoint-weighted objective that directly penalizes errors in this contribution. 
Across two redundantly actuated musculoskeletal humanoid benchmarks, \name improves motion generalization success rate by $159\%$ over all baselines on average, while reducing training cost by $2.33\times$ and $1.56\times$ compared with differentiable simulation.
\end{abstract}

\section{Introduction}
\label{sec:intro}

Physics-based humanoid control aims to reproduce diverse human motions under physical dynamics, with applications in character animation, biomechanics, and embodied intelligence~\cite{peng2018deepmimic,peng2021amp,tessler2024maskedmimic,MyoSuite2022,twist,luo2023perpetual,pdp,videomimic,advlocomotion}.
Reinforcement learning (RL) has driven steady progress in physics-based motion imitation~\cite{peng2018deepmimic,peng2021amp,luo2023perpetual}.
Musculoskeletal humanoids go a step further by modeling the muscle-tendon units that generate human movement, offering a physiologically grounded account of motor control.
This realism comes at a cost: many muscles redundantly actuate far fewer joint degrees of freedom, so the control problem is high-dimensional and underdetermined~\cite{valero2015exploring,cohn2023muscle,denizdurduran2022optimum,yan2024ctrl,tirinzoni2025zero}.
Most existing approaches still rely on RL, whose zeroth-order updates require extensive simulator interaction~\cite{chiappa2024acquiring,schumacher2025emergence,badie2025bioinspired}.
Learned-dynamics methods such as SuperMimic~\cite{liao2026supermimic} instead backpropagate through a differentiable world model, enabling efficient first-order policy optimization and substantially reducing training cost.

\begin{figure}
    \centering
    % \vspace{-5pt}
    \subfloat[]{\includegraphics[width=0.53\columnwidth]{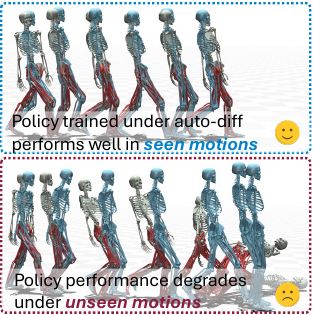}
    \label{fig:motivation_generalization}
    }
    \hspace{0pt}
    \subfloat[]{\includegraphics[width=0.41\columnwidth]{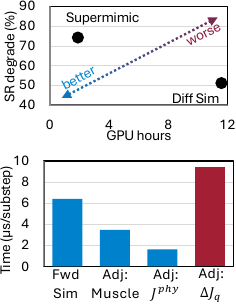}
    \label{fig:motivation_timedecompose}
    }
    \vspace{-10pt}
    \caption{(a) Policies optimized through learned dynamics perform well on seen motions but generalize poorly to unseen motions. (b) (\emph{Top}): Differentiable simulation provides better generalization at substantially higher cost, (\emph{Bottom}): with the expensive residual $\Delta\mathbf{J}_q$ dominating the backward computation.}
    \label{fig:motivation}
    \vspace{-20pt}
\end{figure}

However, policies trained this way often fail to generalize.
As shown in Fig.~\ref{fig:motivation_generalization}, a policy optimized through world-model auto-differentiation imitates training motions accurately yet fails to track unseen running motions.
We trace this gap to a mismatch between how world models are trained and how they are used.
A world model is trained to predict the next state, whereas first-order optimization consumes its Jacobians with respect to states and controls, which forward-prediction supervision does not constrain.
Muscle redundancy widens this mismatch: in the KINESIS MyoLegs model, 80 muscles actuate only 14 independent joint degrees of freedom, leaving a 66-dimensional muscle-force null space in which different muscle commands produce identical joint-level effects.
A world model can therefore reproduce training trajectories closely while returning biased policy gradients that suffice to fit repeatedly seen motions but miss the sensitivities needed for new ones.
Differentiable simulators avoid this problem by computing gradients directly from the physical dynamics~\cite{ren2022diffmimic,xu2022shac,lu2026nablamimic}, and they generalize substantially better (Fig.~\ref{fig:motivation_timedecompose}, top).
Exact differentiation through repeated muscle, rigid-body, and contact dynamics, however, is expensive.
Two observations guide how we reduce this cost.
First, the cost is concentrated: muscle dynamics and most rigid-body Jacobian blocks can be differentiated cheaply from known physics and constraint-solver quantities, while the backward pass is dominated by a single term, the configuration-dependent residual $\Delta\mathbf{J}_q$ of the position Jacobian (Fig.~\ref{fig:motivation_timedecompose}, bottom).
Second, the forward trajectory cannot be safely approximated: contact-rich dynamics are sensitive enough that physics-based gradients evaluated along slightly inaccurate predicted trajectories already deviate substantially.
Reliable gradients therefore require the true simulator rollout, but not exact evaluation of every derivative.

Building on these, we introduce \name, a hybrid physics--neural adjoint method for generalizable musculoskeletal control.
\name runs the simulator forward to keep states and contacts exact, retains the cheap muscle and rigid-body derivatives in the backward pass, and replaces only $\Delta\mathbf{J}_q$ with a learned correction.
Because this residual affects the policy gradient only through its projection onto the incoming adjoint, element-wise accuracy is the wrong target; we instead train the correction with an adjoint-weighted objective that prioritizes the cotangent directions exercised during backpropagation.
The result is first-order policy optimization with gradients close to those of exact differentiable simulation at a fraction of the cost.

Our main contributions are as follows:
\begin{itemize}
    \item We analyze gradient fidelity in musculoskeletal policy optimization, examining how muscle redundancy and contact-sensitive trajectory errors limit the reliability of learned-dynamics gradients.
    \item We propose \name, a hybrid physics–neural adjoint method for efficient and generalizable musculoskeletal policy learning. It preserves simulator rollouts and efficiently computable physical derivatives while learning only the position-Jacobian residual that dominates backward computation.
    \item We introduce an adjoint-weighted objective that penalizes errors in the residual’s contribution to the backward signal, aligning residual learning with policy optimization.
    \item Across the leg and whole-body benchmarks, \name improves success on unseen motions by $127.1\%$ and $190.7\%$ over the average baseline performance, respectively. Compared with differentiable simulation, it achieves comparable generalization while reducing training cost by $2.33\times$ and $1.56\times$.
\end{itemize}

% \squishlist
%     {\item \textbf{Analysis of gradient fidelity under redundant actuation}: We show that accurate forward prediction does not imply accurate policy gradients, identify derivative fidelity as a key limitation of learned-dynamics optimization for musculoskeletal humanoids, and analyze how muscle redundancy and contact sensitivity aggravate it.
%     }
%     {\item \textbf{Physics-preserving hybrid adjoint}: We propose \name, which keeps the simulator rollout and efficiently computable physical derivatives and learns only the expensive position-Jacobian residual, reducing the cost of differentiable simulation without sacrificing trajectory fidelity.
%     }
%     {\item \textbf{Adjoint-weighted residual learning}: We introduce a training objective that weights residual errors by their contribution to the backward signal, aligning the learned correction with the gradients that policy optimization actually uses.
%     }
%     {\item \textbf{Evaluation on KINESIS}: On unseen motions, \name reaches a gradient cosine similarity of 0.960 with exact simulator gradients at roughly half the gradient cost, and its policies achieve XX\% success on held-out running motions, compared with 66.7\% using exact simulator gradients and 5.6--20.0\% using learned-dynamics gradients.
%     }
% \squishend

\section{Related Work}

\noindent\textbf{Physical and Musculoskeletal Motion Imitation}.~
Reinforcement learning (RL) is the dominant paradigm for physics-based humanoid control.
DeepMimic~\cite{peng2018deepmimic} established RL-based imitation of dynamic motions, and subsequent work broadened controller capabilities through adversarial motion priors, latent skill representations, and universal motion tracking~\cite{peng2021amp,tessler2023calm,luo2023perpetual,tessler2024maskedmimic}.
Recent methods target generalization to unseen motions through improved motion representations and training strategies~\cite{yin2026unitracker,li2026omnitrack}.
In parallel, physiologically realistic platforms such as MyoSuite~\cite{caggiano2022myosuite} have made musculoskeletal control increasingly practical.
MyoDex~\cite{caggiano2023myodex} learns transferable behavioral priors for musculoskeletal manipulation, SAR~\cite{berg2023sar} exploits muscle synergies to reduce the effective actuation dimension, and KINESIS~\cite{simos2025kinesis} and MuscleMimic~\cite{li2026musclemimic} scale musculoskeletal imitation to diverse human motions.
These approaches improve generalization by changing what the policy sees or how actuation is parameterized, and they largely optimize through zeroth-order RL.
We instead study generalization from the perspective of the gradient signal itself: we keep the full muscle space and ask how faithful the first-order derivatives used for policy optimization must be.

\noindent\textbf{Learned Dynamics and Derivative-Aware Model Learning}.~
Learned dynamics models offer a more sample-efficient route to policy learning.
RWM~\cite{li2025robotic} uses a dual-autoregressive world model to capture long-horizon robot dynamics and optimizes policies on imagined trajectories.
SuperMimic~\cite{liao2026supermimic} backpropagates through a differentiable world model for efficient first-order humanoid motion imitation, and HumanoidNDM~\cite{chen2026humanoidndm} uses differentiable neural dynamics for data-efficient policy fine-tuning from real-world interactions.
Because such models are typically trained on forward prediction, their Jacobians are not directly supervised.
Sobolev training~\cite{czarnecki2017sobolev} addresses this by fitting derivatives alongside function values, and gradient-aware model-based policy search~\cite{d2020gradient} weights model learning by each transition's contribution to policy-gradient estimation.
\name shares the motivation that model accuracy should be judged by its effect on policy gradients, but differs in what is learned: rather than approximating the full dynamics or its derivatives, it keeps the simulator forward pass and known physical derivatives and learns only a local Jacobian residual, weighted along the adjoint directions that policy backpropagation actually exercises.

\noindent\textbf{Differentiable Simulation for Humanoid Control}.~
Differentiable simulators enable first-order policy optimization by propagating gradients through the physical dynamics.
PODS~\cite{mora2021pods} uses simulator derivatives for direct policy improvement, and SHAC~\cite{xu2022shac} combines short-horizon differentiable rollouts with a learned value function to optimize policies under complex dynamics.
Suh et al.~\cite{suh2022differentiable} analyze when first-order gradient estimators remain reliable in stiff and discontinuous systems, a concern that is acute for contact-rich locomotion.
DiffMimic~\cite{ren2022diffmimic} applies differentiable physics to human motion imitation, and $\nabla$Mimic~\cite{lu2026nablamimic} uses adjoint-based differentiation of constrained dynamics for efficient humanoid motion tracking with precise simulator gradients.
\name builds on adjoint-based differentiable simulation and targets its remaining cost bottleneck in musculoskeletal settings.
We show that the backward pass is dominated by the configuration-dependent residual of the position Jacobian, and that omitting it severely degrades gradient fidelity.
\name thus replaces only this residual with an adjoint-weighted neural correction, giving a hybrid physics--neural backward pass that approaches exact-gradient fidelity at lower cost.
\section{Method}
\label{sec:method}

\subsection{Physical and Adjoint Simulation for Musculoskeletal Control}
\label{sec:background}

We first formulate the physical simulation and adjoint computation used for musculoskeletal motion control. At control step $t$, the policy $\pi_\theta$ receives the observation $\mathbf{o}_t$ and outputs muscle-length targets $\mathbf{a}_t$. The simulator converts these targets through muscle dynamics into muscle forces $\mathbf{f}_t$, which generate generalized joint forces according to
\begin{equation}
    \boldsymbol{\tau}_t
    =
    \mathbf{R}(\mathbf{q}_t)^\top \mathbf{f}_t,
    \label{eq:muscle_force}
\end{equation}
where $\mathbf{q}_t$ denotes the generalized coordinates and $\mathbf{R}(\mathbf{q}_t)$ is the configuration-dependent muscle moment-arm matrix. Rigid-body dynamics, contact, and numerical integration then advance the complete simulator state $\mathbf{x}_t$, which includes generalized coordinates, velocities, and muscle states,
\begin{equation}
    \mathbf{x}_{t+1}
    =
    F(\mathbf{x}_t,\mathbf{a}_t).
    \label{eq:sim_transition}
\end{equation}
A control step is internally evaluated through multiple physics substeps, so $F$ represents the composition of muscle, rigid-body, contact, and integration updates. We provide the detailed dynamics equations in the Appendix.~\ref{app:simulation_adjoint} and illustrate the relevant simulation components in Fig.~\ref{fig:method}, retaining below only the derivatives of $F$ needed for our analysis.

\noindent\textbf{Adjoint simulation for policy optimization}.~
Given a rollout objective
\begin{equation}
    \mathcal{L}(\theta)
    =
    \sum_{t=0}^{T-1}
    \ell(\mathbf{x}_t,\mathbf{a}_t),
    \qquad
    \mathbf{a}_t=\pi_\theta(\mathbf{o}_t),
    \label{eq:policy_objective}
\end{equation}
in which $\mathbf{o}_t$ denotes the policy observation, which contains the simulator state together with the reference-motion information used for motion tracking. First-order policy optimization differentiates the objective backward through the simulated trajectory.
Let $\boldsymbol{\psi}_t$ denote the trajectory-level adjoint, representing the sensitivity of the future objective to the simulator state $\mathbf{x}_t$.
It is propagated backward through the closed-loop transition
$\mathbf{x}_{t+1}=F(\mathbf{x}_t,\pi_\theta(\mathbf{o}_t))$ as
\begin{equation}
    \boldsymbol{\psi}_t
    =
    \frac{\partial \ell(\mathbf{x}_t,\mathbf{a}_t)}
         {\partial \mathbf{x}_t}
    +
    \left(
        \frac{\partial \mathbf{a}_t}{\partial \mathbf{x}_t}
    \right)^{\!\top}
    \frac{\partial \ell(\mathbf{x}_t,\mathbf{a}_t)}
         {\partial \mathbf{a}_t}
    +
    \left(
        \frac{d\mathbf{x}_{t+1}}{d\mathbf{x}_t}
    \right)^{\!\top}
    \boldsymbol{\psi}_{t+1}.
    \label{eq:adjoint}
\end{equation}
The resulting backward signal is propagated through the physics substeps within each control step and ultimately through the policy $\pi_\theta$ to update its parameters.

As illustrated in Fig.~\ref{fig:method}, within each simulator substep, the incoming adjoint $\boldsymbol{\mu}$ is propagated backward through the rigid-body dynamics to the generalized-force adjoint $\boldsymbol{\lambda}_{\tau}$ and subsequently through the muscle dynamics to the muscle-force adjoint $\boldsymbol{\lambda}_{f}$.
The rigid-body backward computation depends on several local Jacobian blocks, among which the position Jacobian $\mathbf{J}_{q}$ is the primary computational bottleneck.
The following sections therefore focus on efficiently approximating $\mathbf{J}_{q}$ while preserving the adjoint information required for policy optimization.

\subsection{Understanding the Difficulty of Generalizable First-Order Optimization Based Control under Redundant Actuation}
\label{sec:generalization_difficulty}
\begin{figure*}
    \centering
    \includegraphics[width=1\textwidth]{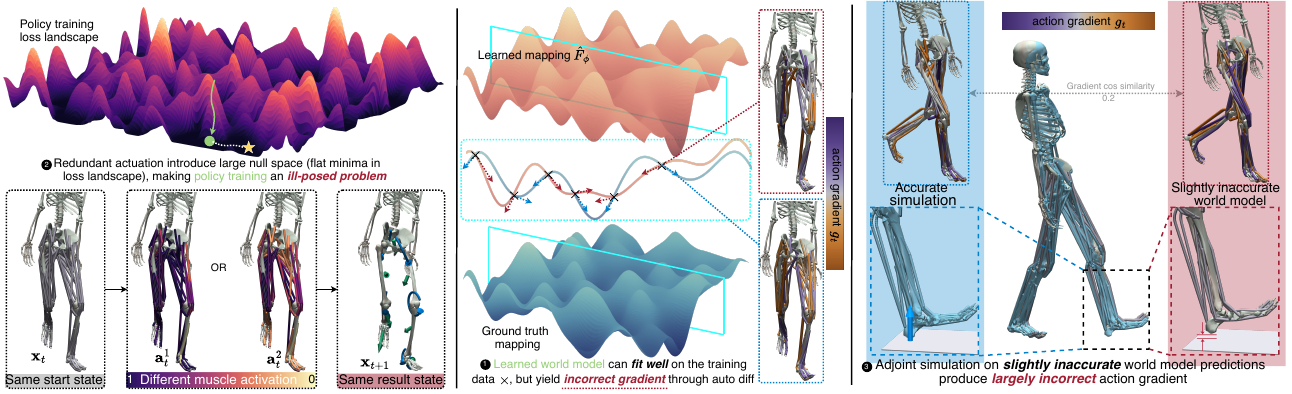}
    \caption{Illustration of the key challenges in generalizable first-order musculoskeletal control. \ding{202} A learned world model can match forward dynamics while producing inaccurate gradients. \ding{203} Redundant muscle actuation allows different muscle activations to produce similar joint-level outcomes, leaving actuator-space sensitivities underconstrained. \ding{204} Small errors in predicted states and contacts can further cause large deviations in the resulting policy gradients.}
    \label{fig:difficulty}
    % \vspace{-10pt}
\end{figure*}

Based on the adjoint formulation above, we analyze the gradient fidelity and computational challenges of generalizable musculoskeletal control.
While learned dynamics enable efficient first-order optimization, inaccurate derivatives can lead to policies that fit training motions but fail to generalize.
Differentiable simulation provides high-fidelity gradients, yet computing them remains expensive.
As illustrated in Fig.~\ref{fig:difficulty}, we attribute these challenges to the following difficulties.

\noindent\ding{202}~\textit{Why can learned-dynamics gradients hinder policy generalization?}
A learned world model $\hat{F}_{\phi}$ is typically optimized to reproduce simulator state transitions through a forward-prediction objective,
\begin{equation}
    \mathcal{L}_{\mathrm{pred}}
    =
    \mathbb{E}_{(\mathbf{x},\mathbf{a})\sim\mathcal{D}}
    \left[
        \left\|
        \hat{F}_{\phi}(\mathbf{x},\mathbf{a})
        -
        F(\mathbf{x},\mathbf{a})
        \right\|_2^2
    \right].
    \label{eq:forward_loss}
\end{equation}
However, policy optimization depends on the local dynamics derivatives propagated through the adjoint computation, which are not explicitly constrained by forward-prediction supervision.
As shown in Fig.~\ref{fig:difficulty}, a world model can accurately predict simulator trajectories while providing substantially different policy gradients.
Such biased gradients may still guide the policy toward successful imitation of repeatedly encountered training motions.
However, the resulting policy may learn control responses that fit these trajectories without capturing the dynamics sensitivities needed to adapt to unseen motion demands.
Consequently, accurate forward prediction and successful training-motion imitation do not necessarily imply generalizable policy optimization.

\noindent\ding{203}~\textit{Why does redundant actuation aggravate derivative ambiguity?}
This difficulty is particularly pronounced in musculoskeletal humanoids, where many muscles actuate a much smaller number of independent joint degrees of freedom.
Let $\mathbf{B}(\mathbf{q})\in\mathbb{R}^{D\times M}$ denote the muscle-force mapping restricted to the constraint-consistent joint coordinates, where $M$ is the number of muscles and $D$ is the number of independent actuated degrees of freedom.
The corresponding joint forces satisfy
\begin{equation}
    \boldsymbol{\tau}_{\mathrm{ind}}
    =
    \mathbf{B}(\mathbf{q})\mathbf{f},
    \qquad
    \dim\ker\mathbf{B}=M-D.
    \label{eq:redundant_actuation}
\end{equation}
For KINESIS MyoLegs, $80$ muscles actuate only $14$ independent joint degrees of freedom, yielding a $66$-dimensional muscle-force null space.
Different muscle-force distributions can therefore produce identical instantaneous joint-level effects, making their underlying sensitivities difficult to infer from observed body motion alone.
In the backward pass, the corresponding generalized-force adjoint $\boldsymbol{\lambda}_{\tau}$ is propagated through this muscle-to-joint mapping to the muscle-force adjoint $\boldsymbol{\lambda}_{f}$.
A learned world model can consequently reproduce training trajectories without accurately capturing the sensitivities required by this backward propagation.
This ambiguity may bias policy optimization toward muscle coordination patterns that succeed on training motions but transfer poorly to unseen motions.

\noindent\ding{204}~\textit{Why must reliable adjoint computation preserve the simulator forward trajectory?}
One possible solution is to compute physics-based adjoints along trajectories predicted by a learned world model.
However, contact-rich dynamics are highly sensitive to the states and constraint conditions at each simulator substep.
Small trajectory discrepancies can alter contact forces, constraint geometry, and the active constraint set, leading to substantially different local dynamics Jacobians.
These discrepancies further accumulate through the adjoint recursion, making even physics-based gradients unreliable when evaluated along approximate trajectories, as illustrated in Fig.~\ref{fig:difficulty}.
Therefore, reliable adjoint computation requires accurate states and contact information from the simulator forward pass.

\noindent\ding{205}~\textit{How can we reduce differentiation cost while preserving gradient fidelity?}
Although simulator rollouts preserve trajectory fidelity, differentiating the complete simulator remains computationally expensive.
We observe that muscle dynamics and the force and velocity Jacobian blocks of rigid-body dynamics can be efficiently differentiated using known physics and quantities available from the constraint solver.
The position Jacobian $\mathbf{J}_{q}$, however, contains expensive configuration-dependent terms, particularly the geometric stiffness of constraint forces as shown in Fig.~\ref{fig:motivation_timedecompose}.
Omitting these terms substantially reduces computation but severely degrades gradient fidelity, as shown in Fig.~\ref{fig:difficulty}.

\begin{figure*}
    \centering
    \includegraphics[width=1\textwidth]{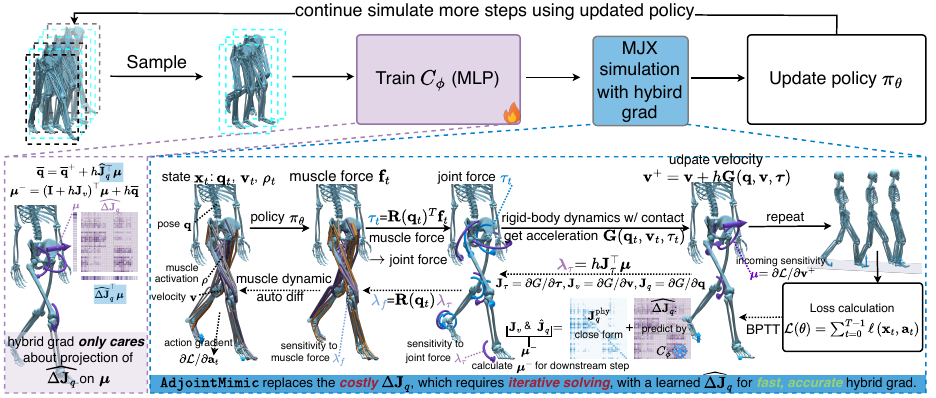}
    \caption{Overview of \name. The simulator provides the forward trajectory, while the backward pass preserves known muscle and rigid-body derivatives and learns only the expensive residual $\Delta\mathbf{J}_q$ of the position Jacobian. An adjoint-weighted objective prioritizes residual accuracy along the backward directions relevant to policy optimization.}
    \label{fig:method}
    % \vspace{-10pt}
\end{figure*}

As illustrated in Fig.~\ref{fig:method}, the rigid-body backward pass receives an incoming adjoint $\boldsymbol{\mu}$, and the position Jacobian contributes to the backward signal through its projection onto $\boldsymbol{\mu}$.
Let $\Delta\mathbf{J}_{q}$ denote the expensive residual of $\mathbf{J}_{q}$ and $\widehat{\Delta\mathbf{J}}_{q}$ its approximation.
The resulting local adjoint error is
\begin{equation}
    \mathbf{e}_{\mathrm{adj}}
    =
    \left(
        \widehat{\Delta\mathbf{J}}_{q}
        -
        \Delta\mathbf{J}_{q}
    \right)^{\top}
    \boldsymbol{\mu}.
    \label{eq:adjoint_error}
\end{equation}
Thus, minimizing the element-wise error of $\Delta\mathbf{J}_{q}$ does not necessarily preserve the gradients required for policy optimization.
An efficient approximation should retain the known physical derivatives while accurately recovering the expensive residual along the cotangent directions exercised during the backward pass.

These observations lead to two requirements for efficient and generalizable first-order policy learning.
\ding{202}~\emph{Policy optimization should preserve the simulator forward trajectory and reliable derivatives from known physics to provide accurate gradients beyond the trajectories represented during training.}
This is particularly important for contact-sensitive dynamics and the redundant muscle-to-joint mapping, where approximate trajectories and forward supervision can lead to unreliable local sensitivities.
\ding{203}~\emph{Gradient computation should exploit efficiently available physical derivatives while restricting learning to the expensive residual $\Delta\mathbf{J}_{q}$, with approximation accuracy prioritized according to its contribution to the incoming adjoint $\boldsymbol{\mu}$.}
Together, these requirements provide the basis for efficient first-order optimization that supports policy generalization to unseen motions.

\subsection{\name: Physics-Preserved Hybrid Adjoint Simulation}
\label{sec:adjointmimic}

To enable efficient and generalizable first-order musculoskeletal control, we propose \name, a hybrid physics-neural adjoint framework that preserves simulator rollouts and efficiently computable derivatives from known physics while learning only the expensive residual $\Delta\mathbf{J}_{q}$.
We further introduce an adjoint-weighted learning objective that prioritizes the contribution of the learned residual to the backward signal.

\subsubsection{Simulator Forward with Physics-Preserved Backward Dynamics}

As discussed in Section~\ref{sec:generalization_difficulty}, reliable adjoint computation requires accurate states and contact conditions throughout the simulator rollout.
\name therefore retains the MJX forward simulation in Eq.~\ref{eq:sim_transition} and records the quantities required for gradient computation at each simulator substep.

We also retain the complete muscle dynamics in the backward pass.
Muscle-length targets are differentiated through the excitation, activation, tendon, and force-generation dynamics, followed by the moment-arm mapping in Eq.~\ref{eq:muscle_force}.
As illustrated in Fig.~\ref{fig:method}, the generalized-force adjoint $\boldsymbol{\lambda}_{\tau}$ is consequently propagated through the known muscle dynamics to the muscle-force adjoint $\boldsymbol{\lambda}_{f}$.
This preserves the muscle-to-joint actuation structure and avoids inferring high-dimensional muscle-space sensitivities from trajectory data.

After muscle forces are mapped to generalized joint forces $\boldsymbol{\tau}$, the rigid-body simulator advances the body state through constrained dynamics.
Let
\begin{equation}
    \mathbf{v}^{+}
    =
    \mathbf{v}
    +
    hG(\mathbf{q},\mathbf{v},\boldsymbol{\tau}),
    \label{eq:rigid_dynamics}
\end{equation}
denote the velocity update at one simulator substep, where $G$ represents the advanced acceleration after the constraint solve and implicit damping, and $h$ is the simulation timestep.
Given the incoming adjoint $\boldsymbol{\mu}$ shown in Fig.~\ref{fig:method}, the rigid-body backward computation propagates sensitivities through the Jacobian blocks of $G$ with respect to $\boldsymbol{\tau}$, $\mathbf{v}$, and $\mathbf{q}$.
The force Jacobian propagates the backward signal to $\boldsymbol{\lambda}_{\tau}$, while the force and velocity Jacobians can be efficiently constructed from known physical equations and quantities available from the constraint solver.
The position Jacobian
\begin{equation}
    \mathbf{J}_{q}
    =
    \frac{\partial G}{\partial\mathbf{q}}
    \label{eq:position_jacobian}
\end{equation}
contains expensive configuration-dependent terms whose full evaluation requires repeated differentiation through rigid-body dynamics.

\subsubsection{Learning Only the Expensive Local Jacobian Residual}

To reduce this cost, we decompose the position Jacobian into an efficiently computable physical component and an expensive residual,
\begin{equation}
    \mathbf{J}_{q}
    =
    \underbrace{\mathbf{J}_{q}^{\mathrm{phy}}}_{\text{known physics}}
    +
    \underbrace{\Delta\mathbf{J}_{q}}_{\text{expensive residual}}.
    \label{eq:jac_decomposition}
\end{equation}
Here, $\mathbf{J}_{q}^{\mathrm{phy}}$ contains the efficiently computable position-dependent terms, including constraint stiffness and impedance derivatives.
The residual $\Delta\mathbf{J}_{q}$ captures the remaining expensive terms, dominated by the geometric stiffness associated with configuration-dependent constraint forces.
This decomposition retains the known physical structure while isolating the primary computational bottleneck of full simulator differentiation.

We train a neural correction model $C_{\phi}$ to approximate this residual,
\begin{equation}
    \widehat{\Delta\mathbf{J}}_{q}
    =
    C_{\phi}(\mathbf{s}),
    \qquad
    \widehat{\mathbf{J}}_{q}
    =
    \mathbf{J}_{q}^{\mathrm{phy}}
    +
    \widehat{\Delta\mathbf{J}}_{q},
    \label{eq:jac_correction}
\end{equation}
where $\mathbf{s}$ consists of local quantities from the same simulator substep, including the canonicalized state, generalized forces, contact information, and constraint forces.
The correction is represented in a heading-aligned joint-space coordinate system, with full coordinate definitions provided in the Appendix.~\ref{app:implementation}.
Unlike a learned world model, $C_{\phi}$ predicts only the local residual $\Delta\mathbf{J}_{q}$ and is independent of the policy that generates the trajectory.
The correction model $C_{\phi}$ is trained online alongside policy optimization using simulator-derived Jacobian residuals.

\subsubsection{Adjoint-Weighted Residual Learning}

Accurately approximating $\Delta\mathbf{J}_{q}$ element-wise does not necessarily preserve the resulting policy gradient.
As shown in Eq.~\ref{eq:adjoint_error} and Fig.~\ref{fig:method}, the learned residual affects the backward computation only through its projection onto the incoming adjoint $\boldsymbol{\mu}$.
Consequently, approximation errors along different Jacobian directions contribute unequally to policy optimization.

To improve gradient fidelity, we introduce an adjoint-weighted objective that prioritizes the derivative directions exercised during policy backpropagation.
Let $\hat{\boldsymbol{\mu}}$ denote the normalized incoming adjoint direction.
We estimate its covariance from training-motion rollouts and formulate the correction objective as
\begin{equation}
    \begin{aligned}
    \boldsymbol{\Sigma}_{\mu}
    &=
    \mathbb{E}
    \left[
        \hat{\boldsymbol{\mu}}
        \hat{\boldsymbol{\mu}}^{\top}
    \right]
    =
    \mathbf{L}\mathbf{L}^{\top},\\
    \mathcal{L}_{\mathrm{adj}}
    &=
    \left\|
        \mathbf{L}^{\top}
        \left(
            \widehat{\Delta\mathbf{J}}_{q}
            -
            \Delta\mathbf{J}_{q}
        \right)
    \right\|_F^2.
    \end{aligned}
    \label{eq:adjoint_weighted_loss}
\end{equation}
This objective minimizes the expected residual approximation error along the cotangent directions encountered during adjoint simulation.
A small element-wise regularization term is additionally applied to stabilize residual fitting, with the complete training objective provided in the Appendix.~\ref{app:implementation}.
By emphasizing errors that directly contribute to the backward signal, the learned correction better preserves the gradient information required for policy optimization.

During policy optimization, \name employs a two-pass gradient computation.
The first pass performs a simulator rollout and records the states, $\mathbf{J}_{q}^{\mathrm{phy}}$, and the predicted residual $\widehat{\Delta\mathbf{J}}_{q}$ at each substep.
The second pass replays the recorded forward values while using the hybrid position Jacobian $\widehat{\mathbf{J}}_{q}$ in Eq.~\ref{eq:jac_correction}.
The neural correction is treated as a fixed local derivative, while the remaining policy, muscle, and integration computations retain their original differentiation.
This enables efficient policy-gradient computation along simulator trajectories using the proposed hybrid physics-neural backward formulation.
\section{Results}
\subsection{Experimental Setup}

\begin{table*}[t]
    \centering
    \caption{Policy generalization and training cost on MyoLegs and MyoFullBody.
    Success rates are reported as mean $\pm$ standard deviation over three random seeds.
    Avg. Improvement is computed relative to the average performance of all baselines within each benchmark.}
    \label{tab:main_results}
    \setlength{\tabcolsep}{7pt}

    \resizebox{\textwidth}{!}{
    \begin{tabular}{cccccc}
        \toprule
        Optimization & Method
        & Training SR (\%) $\uparrow$
        & Running SR (\%) $\uparrow$
        & Turning SR (\%) $\uparrow$
        & GPU Hours $\downarrow$ \\
        \midrule

        \multicolumn{6}{c}{\textbf{MyoLegs}} \\
        \midrule

        Zeroth-order
        & SONIC
        & $0.25 \pm 0.09$
        & $0.00 \pm 0.00$
        & $0.00 \pm 0.00$
        & 11.60 \\

        \addlinespace[2pt]

        \multirow{5}{*}{Auto-diff}
        & SuperMimic
        & $93.85 \pm 2.60$
        & $15.19 \pm 3.21$
        & $30.91 \pm 5.74$
        & 1.89 \\

        & SuperMimic-Sobolev
        & $94.21 \pm 1.55$
        & $15.56 \pm 2.22$
        & $32.34 \pm 5.67$
        & 2.40 \\

        & SuperMimic-SAM
        & $94.72 \pm 2.47$
        & $18.15 \pm 2.80$
        & $29.91 \pm 6.66$
        & 2.46 \\

        & RWM
        & $95.58 \pm 0.55$
        & $18.89 \pm 1.92$
        & $39.74 \pm 6.03$
        & 5.24 \\

        & HumanoidNDM
        & $94.61 \pm 0.32$
        & $17.78 \pm 2.94$
        & $34.19 \pm 6.32$
        & 2.82 \\

        \addlinespace[2pt]

        Differentiable Sim.
        & NablaMimic
        & $98.98 \pm 1.01$
        & $\mathbf{75.93 \pm 3.90}$
        & $39.74 \pm 6.72$
        & 11.58 \\

        \addlinespace[2pt]

        \rowcolor{gray!15}
        Hybrid
        & \name
        & $\mathbf{99.09 \pm 0.61}$
        & $70.74 \pm 9.71$
        & $\mathbf{43.59 \pm 2.22}$
        & 4.98 \\

        \multicolumn{2}{c}{\textit{Avg. Improvement}}
        & +21.2\%
        & +206.6\%
        & +47.5\%
        & +8.2\% \\

        \midrule

        \multicolumn{6}{c}{\textbf{MyoFullBody}} \\
        \midrule

        Zeroth-order
        & SONIC
        & $0.06 \pm 0.10$
        & $0.00 \pm 0.00$
        & $0.00 \pm 0.00$
        & 72.54 \\

        \addlinespace[2pt]

        \multirow{5}{*}{Auto-diff}
        & SuperMimic
        & $76.22 \pm 2.31$
        & $19.17 \pm 6.17$
        & $28.92 \pm 6.37$
        & 6.56 \\

        & SuperMimic-Sobolev
        & $69.78 \pm 2.79$
        & $14.17 \pm 9.38$
        & $22.55 \pm 2.45$
        & 9.58 \\

        & SuperMimic-SAM
        & $62.44 \pm 10.87$
        & $12.08 \pm 7.11$
        & $15.85 \pm 5.89$
        & 7.76 \\

        & RWM
        & $80.94 \pm 3.40$
        & $12.92 \pm 1.91$
        & $23.69 \pm 4.17$
        & 5.15 \\

        & HumanoidNDM
        & $64.44 \pm 5.29$
        & $10.42 \pm 6.41$
        & $17.48 \pm 3.96$
        & 9.45 \\

        \addlinespace[2pt]

        Differentiable Sim.
        & NablaMimic
        & $84.44 \pm 0.51$
        & $\mathbf{79.17 \pm 1.91}$
        & $45.10 \pm 1.47$
        & 72.50 \\

        \addlinespace[2pt]

        \rowcolor{gray!15}
        Hybrid
        & \name
        & $\mathbf{84.83 \pm 0.17}$
        & $77.08 \pm 3.82$
        & $\mathbf{47.55 \pm 4.19}$
        & 46.40 \\

        \multicolumn{2}{c}{\textit{Avg. Improvement}}
        & +35.5\%
        & +264.7\%
        & +116.7\%
        & $-$77.0\% \\

        \bottomrule
    \end{tabular}
    }
\end{table*}
\noindent\textbf{Datasets}.~
We evaluate on two redundant musculoskeletal humanoids, MyoLegs from KINESIS~\cite{simos2025kinesis} and MyoFullBody~\cite{MyoSuite2022}. MyoLegs uses 80 muscles to actuate 14 independent joint DoFs, while MyoFullBody scales to 354 muscle actuators. We use 1,054 MyoLegs and 953 MyoFullBody motion clips and split them by motion type. Running and three left-turning motions are held out for testing, where running evaluates generalization to unseen gait patterns and turning evaluates generalization to unseen motion directions.

\noindent\textbf{Baselines}.~
We compare two classes of first-order policy optimization baselines according to their gradient source.
\ul{\textit{Learned-dynamics methods}} obtain gradients by automatic differentiation through a world model, including SuperMimic~\cite{liao2026supermimic}, SuperMimic-SAM~\cite{foret2020sharpness}, SuperMimic-Sobolev~\cite{czarnecki2017sobolev}, RWM~\cite{li2025robotic}, and HumanoidNDM~\cite{gu2024humanoid}.
These variants test whether improved model generalization, direct derivative supervision, or more advanced dynamics models can improve learned gradients.
NablaMimic~\cite{lu2026nablamimic} represents \ul{\textit{differentiable simulation}}, where policy gradients are computed directly through the simulator.

\noindent\textbf{Training Details}.~
All first-order optimization baselines follow the same SuperMimic-style training pipeline with 4,096 parallel environments.
Each policy update uses 1,024 rollout windows of 32 control steps, and the policy is parameterized by a four-layer MLP with hidden dimensions 2048--1024--512--256.
All networks are optimized with Adam.
For \name, the correction model $C_\phi$ is a three-layer MLP with hidden width 4096 on MyoLegs and 8192 on MyoFullBody.
$C_\phi$ is trained online together with the policy using Jacobian-residual labels collected from the current replay buffer.
All experiments use NVIDIA H100 GPUs.
Please refer to the Appendix.~\ref{app:implementation} and ~\ref{app:sensitivity} for the remaining implementation details and hyperparameter sweeping results.

\noindent\textbf{Evaluation}.~
We evaluate each deterministic policy in the MJX simulator from the first frame of every motion clip. A clip is successful if the policy tracks it to completion without the mean tracked-body position error exceeding $0.15$\,m. We report success rates on training and held-out test motions, with test performance further separated into running and turning, and use validation success rate for checkpoint selection. We additionally report GPU hours to measure training cost.

\subsection{Main Results}

Table~\ref{tab:main_results} compares policy generalization and training cost on MyoLegs and MyoFullBody, with success rates reported over three random seeds.
The zeroth-order optimization, SONIC, achieves near-zero success under the same GPU-hour budget as the differentiable-simulator baseline, due to the high computational cost of simulation and the low sample efficiency of zeroth-order optimization.
In contrast, learned-dynamics methods efficiently fit the training motions on MyoLegs, but generalize poorly to the held-out motions.
This gap remains after directly supervising model derivatives with Sobolev training, improving world-model generalization with SAM, or replacing the MLP with stronger dynamics models such as RWM and HumanoidNDM.
The same trend holds on MyoFullBody, where learned-dynamics methods achieve substantially higher training success than test success despite the increased model capacity and tuned optimization settings.
Together, these results indicate that neither stronger forward modeling nor improved world-model training is sufficient when policy gradients are obtained by differentiating learned dynamics.

Our test split evaluates two complementary forms of generalization.
Running introduces unseen gait and body-motion patterns, while the held-out left-turning motions evaluate directional generalization with right-turning counterparts retained in training.
Although directional generalization can be targeted by handcrafted augmentation such as mirroring, our goal is to improve policy generalization without motion-specific augmentation.
NablaMimic substantially improves both forms of generalization, demonstrating the benefit of simulator-derived gradients.
Across both benchmarks, \name achieves comparable running performance and consistently higher turning success while requiring substantially less training cost than differentiable simulation.
These results show that preserving reliable physical derivatives is critical for generalizable first-order optimization, while learning only the expensive Jacobian residual retains this benefit with substantially lower computational cost.
\subsection{Efficiency Analysis}
\begin{figure}
    \centering
    % \vspace{-5pt}
    \subfloat[]{\includegraphics[width=0.48\columnwidth]{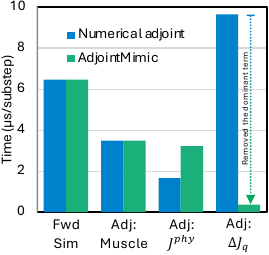}
    \label{fig:speedup}
    }
    \hspace{0pt}
    \subfloat[]{\includegraphics[width=0.46\columnwidth]{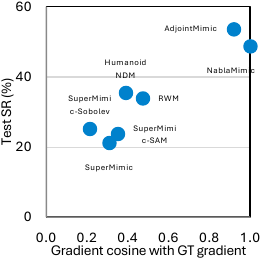}
    \label{fig:correlation}
    }
    \vspace{-10pt}
    \caption{Gradient efficiency and fidelity on MyoLegs. (a) Per-substep cost breakdown. (b) Gradient fidelity versus test success on unseen motions.}
    \label{fig:motivation}
    % \vspace{-20pt}
\end{figure}

Fig.~\ref{fig:speedup} analyzes the source of the computational saving.
The simulator forward pass and muscle adjoint have similar costs for both methods.
The main overhead of differentiable simulation comes from evaluating the expensive residual $\Delta\mathbf{J}_q$.
\name replaces this computation with the learned correction $C_\phi$, removing the dominant backward cost and reducing the overall training cost.

\subsection{Gradient Fidelity and Generalization}
\begin{figure}
    \centering
    \includegraphics[width=1\columnwidth]{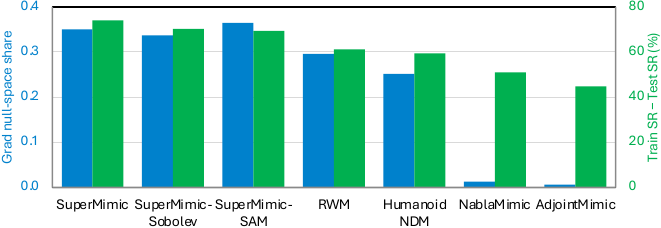}
    \caption{Null-space gradient share and generalization gap across methods. Learned-dynamics gradients contain larger null-space components and show poorer generalization, while simulator-derived and hybrid gradients largely suppress them.}
    \label{fig:nullspace}
    \vspace{-10pt}
\end{figure}

Fig.~\ref{fig:correlation} compares gradient fidelity with test performance.
Learned-dynamics methods have lower cosine similarity with the differentiable-simulator gradient and also generalize poorly to unseen motions.
RWM and HumanoidNDM improve both gradient fidelity and test performance, while \name produces gradients close to the differentiable-simulator gradient and achieves similar generalization. 
Fig.~\ref{fig:nullspace} further explains where these gradient errors arise.
At each sampled state, we compute the one-step action Jacobian $\mathbf{J}_a=\partial[\mathbf{q}^{+},\mathbf{v}^{+}]/\partial\mathbf{a}\in\mathbb{R}^{68\times80}$ and use its SVD to define the $66$-dimensional null space orthogonal to the $14$ dominant actuation directions.
We measure the null-space gradient share as $\|\mathbf{V}_{\mathrm{null}}^\top\mathbf{g}\|_2^2/\|\mathbf{g}\|_2^2$ and report the median over sampled policy windows from each method.
Under redundant actuation, different muscle activations can produce the same joint-level effect, leaving the imitation objective weakly constrained along these null-space directions.
Learned-dynamics methods place $25$--$37\%$ of their action gradients in this null space and show large gaps between training and test performance.
In contrast, the simulator-derived and hybrid gradients place only about $1\%$ or less in these directions and generalize substantially better.
These results support our analysis that inaccurate gradients along redundant control directions are a major source of poor generalization in learned-dynamics optimization.

\subsection{Ablation Study}
\begin{table}[t]
    \centering
    \caption{Ablation study on MyoLegs. Success-rate changes are measured relative to the complete \name.}
    \label{tab:ablation}
    \setlength{\tabcolsep}{2.5pt}
    \begin{tabularx}{\columnwidth}{
        >{\centering\arraybackslash}X
        >{\centering\arraybackslash}p{0.18\columnwidth}
        >{\centering\arraybackslash}p{0.18\columnwidth}
        >{\centering\arraybackslash}p{0.15\columnwidth}}
        \toprule
        Method
        & \makecell{Train SR\\Change}
        & \makecell{Test SR\\Change}
        & \makecell{GPU\\Cost $\downarrow$} \\
        \midrule

        \rowcolor{gray!15}
        \name
        & $+0.00\%$
        & $+0.00\%$
        & $1.00\times$ \\

        $-$ Adjoint-weighted term
        & $+1.06\%$
        & $-4.63\%$
        & $1.00\times$ \\

        $-$ Learned residual
        & $-2.90\%$
        & $-25.00\%$
        & $1.58\times$ \\

        \makecell{$-$ Adjoint surrogate\\(NablaMimic)}
        & $+1.37\%$
        & $-4.93\%$
        & $2.33\times$ \\

        \makecell{$-$ Physics gradient\\(SuperMimic)}
        & $-3.21\%$
        & $-32.40\%$
        & $0.38\times$ \\

        \bottomrule
    \end{tabularx}
\end{table}

Table~\ref{tab:ablation} studies the contribution of each component of \name on MyoLegs.
Removing the adjoint-weighted objective slightly improves training success but reduces test success by $4.63\%$, showing that the weighting mainly improves generalization instead of fitting the training motions.
Removing the learned residual causes a much larger $25.00\%$ drop on the test set, confirming that the efficiently computed physical Jacobian alone is insufficient for accurate policy optimization.
Replacing our hybrid adjoint with full differentiable-simulator gradients does not improve test performance and increases the training cost by $2.33\times$.
Finally, replacing the physics-based gradient with SuperMimic reduces test success by $32.40\%$, showing that preserving simulator-derived derivatives is critical for generalization.
Together, these results show that the physics-based backward pass provides the main source of reliable gradients, while the learned residual and adjoint-weighted objective recover the remaining accuracy needed for generalizable policy optimization.
\section{Conclusion}

In this work, we propose \name, a hybrid physics--neural adjoint method for efficient and generalizable musculoskeletal policy learning.
\name addresses unreliable learned-dynamics gradients by preserving simulator rollouts and efficiently computable physical derivatives while learning only the position-Jacobian residual that dominates backward computation.
Across two redundantly actuated musculoskeletal humanoid benchmarks, \name improves motion generalization success rate by $159\%$ over all baselines on average, while reducing training cost by $2.33\times$ and $1.56\times$ compared with differentiable simulation.
\section{LLM Usage Statement}
In this work, the author use LLM only for method implementation and polish the manuscript, in which all the generated content is under careful review.
{
    \small
    \bibliographystyle{ieeenat_fullname}
    \bibliography{ref}
}
\clearpage
\setcounter{page}{1}
\maketitlesupplementary

% \section{Rationale}
% \label{sec:rationale}
% % 
% Having the supplementary compiled together with the main paper means that:
% % 
% \begin{itemize}
% \item The supplementary can back-reference sections of the main paper, for example, we can refer to \cref{sec:intro};
% \item The main paper can forward reference sub-sections within the supplementary explicitly (e.g. referring to a particular experiment); 
% \item When submitted to arXiv, the supplementary will already included at the end of the paper.
% \end{itemize}
% % 
% To split the supplementary pages from the main paper, you can use \href{https://support.apple.com/en-ca/guide/preview/prvw11793/mac#:~:text=Delete%20a%20page%20from%20a,or%20choose%20Edit%20%3E%20Delete).}{Preview (on macOS)}, \href{https://www.adobe.com/acrobat/how-to/delete-pages-from-pdf.html#:~:text=Choose%20%E2%80%9CTools%E2%80%9D%20%3E%20%E2%80%9COrganize,or%20pages%20from%20the%20file.}{Adobe Acrobat} (on all OSs), as well as \href{https://superuser.com/questions/517986/is-it-possible-to-delete-some-pages-of-a-pdf-document}{command line tools}.

\section{Appendix}

\subsection{Detailed Forward and Adjoint Simulation}
\label{app:simulation_adjoint}

\noindent\textbf{Forward simulation}.~
As defined in Eq.~\ref{eq:sim_transition}, one control step maps
$(\mathbf{x}_t,\mathbf{a}_t)$ to $\mathbf{x}_{t+1}$ through muscle dynamics,
constrained rigid-body dynamics, and numerical integration.
The simulator state
$\mathbf{x}_t$ contains the generalized coordinates $\mathbf{q}$,
generalized velocities $\mathbf{v}$, muscle activations, and muscle
length and velocity states.
Each control step contains five simulator substeps with timestep $h$, while the muscle-length target $\mathbf{a}_t$ is held fixed.
For clarity, we omit the control-step index $t$ below and use $k$ to
index these substeps.

At substep $k$, the muscle-length target is converted by the excitation
controller into muscle activation, followed by MuJoCo's
force--length--velocity model,
\begin{equation}
    \mathbf{f}_k
    =
    \mathbf{f}^{A}
    (\boldsymbol{\ell}_k,\dot{\boldsymbol{\ell}}_k)
    \odot\boldsymbol{\alpha}_k
    +
    \mathbf{f}^{P}(\boldsymbol{\ell}_k),
    \qquad
    \boldsymbol{\tau}_k
    =
    \mathbf{R}(\mathbf{q}_k)^{\top}\mathbf{f}_k ,
    \label{eq:app_muscle}
\end{equation}
where
$\boldsymbol{\ell}_k=\boldsymbol{\ell}(\mathbf{q}_k)$,
$\dot{\boldsymbol{\ell}}_k=\mathbf{R}(\mathbf{q}_k)\mathbf{v}_k$,
and $\mathbf{R}(\mathbf{q}_k)$ is the moment-arm matrix.
The activation and muscle states are updated at every simulator substep.

\noindent\textbf{Constrained rigid-body dynamics}.~
Given the generalized muscle force $\boldsymbol{\tau}_k$, the
unconstrained acceleration is
\begin{equation}
    \dot{\mathbf{v}}^{0}_k
    =
    \mathbf{M}(\mathbf{q}_k)^{-1}
    \left(
        \boldsymbol{\tau}_k
        +
        \mathbf{f}^{\mathrm{pass}}(\mathbf{q}_k,\mathbf{v}_k)
        -
        \mathbf{c}(\mathbf{q}_k,\mathbf{v}_k)
    \right),
    \label{eq:app_unconstrained}
\end{equation}
where $\mathbf{M}$ is the joint-space inertia matrix and
$\mathbf{c}$ contains Coriolis, centrifugal, and gravity terms.
MJX then resolves joint constraints and contacts with a soft-constraint
solve,
\begin{equation}
    \dot{\mathbf{v}}^{*}_k
    =
    \arg\min_{\dot{\mathbf{v}}}
    \frac{1}{2}
    (\dot{\mathbf{v}}-\dot{\mathbf{v}}^{0}_k)^{\top}
    \mathbf{M}
    (\dot{\mathbf{v}}-\dot{\mathbf{v}}^{0}_k)
    +
    \sum_e
    \frac{1}{2}D_e
    \left[
        \mathbf{j}_e\dot{\mathbf{v}}
        -
        a^{\mathrm{ref}}_e
    \right]_e^2 ,
    \label{eq:app_constraint}
\end{equation}
where $\mathbf{j}_e$ denotes a constraint row,
$a^{\mathrm{ref}}_e$ encodes its position and velocity correction,
and $D_e$ is the corresponding soft-constraint weight.
The resulting acceleration is integrated according to
\begin{equation}
    G(\mathbf{q}_k,\mathbf{v}_k,\boldsymbol{\tau}_k)
    =
    (\mathbf{M}+h\mathbf{B})^{-1}
    \mathbf{M}\dot{\mathbf{v}}^{*}_k,
\end{equation}
\begin{equation}
    \mathbf{v}_{k+1}
    =
    \mathbf{v}_k
    +
    hG(\mathbf{q}_k,\mathbf{v}_k,\boldsymbol{\tau}_k),
    \qquad
    \mathbf{q}_{k+1}
    =
    \mathbf{q}_k\oplus h\mathbf{v}_{k+1},
    \label{eq:app_rigid_update}
\end{equation}
which corresponds to Eq.~\ref{eq:rigid_dynamics} in the main text.

\noindent\textbf{Adjoint simulation}.~
The trajectory-level adjoint $\boldsymbol{\psi}_t$ in
Eq.~\ref{eq:adjoint} is propagated backward through the simulator
substeps.
Within each substep, let $\boldsymbol{\mu}_k$ denote the adjoint
arriving at the rigid-body velocity update.
Using the same Jacobian notation as the main text,
\begin{equation}
    \mathbf{J}_q
    =
    \frac{\partial G}{\partial\mathbf{q}},
    \qquad
    \mathbf{J}_v
    =
    \frac{\partial G}{\partial\mathbf{v}},
    \qquad
    \mathbf{J}_{\tau}
    =
    \frac{\partial G}{\partial\boldsymbol{\tau}},
    \label{eq:app_jacobians}
\end{equation}
the rigid-body backward step propagates
\begin{equation}
    \boldsymbol{\lambda}_{\tau,k}
    =
    h\mathbf{J}_{\tau}^{\top}\boldsymbol{\mu}_k,
    \qquad
    \bar{\mathbf{q}}_k
    \mathrel{+}=
    h\mathbf{J}_{q}^{\top}\boldsymbol{\mu}_k,
    \qquad
    \bar{\mathbf{v}}_k
    \mathrel{+}=
    (\mathbf{I}+h\mathbf{J}_{v})^{\top}\boldsymbol{\mu}_k .
    \label{eq:app_rigid_adjoint}
\end{equation}
The generalized-force adjoint is subsequently propagated through the
muscle-to-joint mapping,
\begin{equation}
    \boldsymbol{\lambda}_{f,k}
    =
    \mathbf{R}(\mathbf{q}_k)
    \boldsymbol{\lambda}_{\tau,k},
    \label{eq:app_muscle_adjoint}
\end{equation}
and then through the force--length--velocity model, activation dynamics,
excitation controller, and policy action.
This gives the backward chain
$\boldsymbol{\mu}\rightarrow\boldsymbol{\lambda}_{\tau}
\rightarrow\boldsymbol{\lambda}_{f}$ illustrated in
Fig.~\ref{fig:method}.

\noindent\textbf{Differentiable-simulator adjoint}.~
For the differentiable-simulator baseline, the iterative constraint
solve in Eq.~\ref{eq:app_constraint} is differentiated at its converged
solution using the implicit function theorem with the active constraint
set fixed.
Let
$\mathbf{g}(\dot{\mathbf{v}}^{*};
\mathbf{q},\mathbf{v},\boldsymbol{\tau})=\mathbf{0}$
denote the first-order optimality condition of the constraint solve and
$\mathbf{H}=\partial\mathbf{g}/\partial\dot{\mathbf{v}}^{*}$.
For an incoming adjoint
$\bar{\dot{\mathbf{v}}}^{*}$,
\begin{equation}
    \boldsymbol{\xi}
    =
    \mathbf{H}^{-\top}\bar{\dot{\mathbf{v}}}^{*},
    \qquad
    \bar{\mathbf{d}}
    =
    -
    \left(
        \frac{\partial\mathbf{g}}{\partial\mathbf{d}}
    \right)^{\top}
    \boldsymbol{\xi},
    \label{eq:app_ift}
\end{equation}
where $\mathbf{d}$ collects the quantities entering the constraint
solve.
The resulting adjoints are propagated through their dependence on
$\mathbf{q}$, $\mathbf{v}$, and $\boldsymbol{\tau}$ by automatic
differentiation.
This provides the reference
$\mathbf{J}_q$, $\mathbf{J}_v$, and $\mathbf{J}_{\tau}$ used by the
differentiable-simulator baseline and by the residual supervision of
\name.

\noindent\textbf{Decomposition of the rigid-body Jacobians}.~
The rigid-body backward pass in Eq.~\ref{eq:app_rigid_adjoint}
requires $\mathbf{J}_{\tau}$, $\mathbf{J}_{v}$, and $\mathbf{J}_{q}$.
The force and velocity Jacobians can be efficiently obtained from
quantities already available from the constraint solve.
Let
\begin{equation}
    \mathbf{K}
    =
    (\mathbf{M}+h\mathbf{B})^{-1}
    \mathbf{M}\mathbf{H}^{-1}.
\end{equation}
Then
\begin{align}
    \mathbf{J}_{\tau}
    &=
    \mathbf{K},
    \label{eq:app_jtau}\\
    \mathbf{J}_{v}
    &=
    -
    \mathbf{K}
    \left[
        \frac{\partial
        (\mathbf{c}-\mathbf{f}^{\mathrm{pass}})}
        {\partial\mathbf{v}}
        +
        \sum_{e\in\mathcal{A}}
        D_e b_e
        \mathbf{j}_e^{\top}\mathbf{j}_e
    \right].
    \label{eq:app_jv}
\end{align}
These blocks preserve the force and velocity derivatives of the
constrained dynamics without differentiating through the complete
simulator.

The position Jacobian contains both efficiently computable
constraint-response terms and substantially more expensive
configuration-dependent derivatives.
Following Eq.~\ref{eq:jac_decomposition} in the main text, we write
\begin{equation}
    \mathbf{J}_{q}
    =
    \mathbf{J}_{q}^{\mathrm{phy}}
    +
    \Delta\mathbf{J}_{q}.
    \label{eq:app_jq_decomposition}
\end{equation}
The physical component is computed directly from the constraint
quantities,
\begin{equation}
    \mathbf{J}_{q}^{\mathrm{phy}}
    =
    -
    \mathbf{K}
    \sum_{e\in\mathcal{A}}
    \mathbf{j}_e^{\top}
    \left[
        D_e s_e
        +
        D'_e
        \left(
            \mathbf{j}_e\dot{\mathbf{v}}^{*}
            -
            a^{\mathrm{ref}}_e
        \right)
    \right]
    \mathbf{p}_e ,
    \label{eq:app_jq_phy}
\end{equation}
where $s_e$ represents the derivative of the constraint restoring
term, $D'_e$ the derivative of the soft-constraint impedance, and
$\mathbf{p}_e$ the position derivative of the corresponding
constraint violation.
These quantities are available from the active constraints and can be
evaluated efficiently without differentiating through collision
detection or the complete rigid-body computation.

The remaining term
\begin{equation}
    \Delta\mathbf{J}_{q}
    =
    \mathbf{J}_{q}
    -
    \mathbf{J}_{q}^{\mathrm{phy}}
    \label{eq:app_jq_residual}
\end{equation}
contains the configuration-dependent derivatives omitted above.
These include the derivatives of the inertia and bias forces and the
geometric stiffness induced by configuration-dependent constraint
Jacobians, contact points, and contact frames.
Evaluating these terms requires differentiation through collision
detection, constraint construction, and rigid-body dynamics at every
simulator substep, which constitutes the dominant cost of the
differentiable-simulator backward pass.
\name therefore preserves
$\mathbf{J}_{q}^{\mathrm{phy}}$, $\mathbf{J}_{v}$, and
$\mathbf{J}_{\tau}$ from known physics and learns only
$\Delta\mathbf{J}_{q}$.

\subsection{Implementation Details}
\label{app:implementation}

\noindent\textbf{Shared Training Setup}.~
All first-order methods are implemented in the same JAX training framework following SuperMimic~\cite{liao2026supermimic}.
They share the MJX environment, observation and reward definitions, policy and critic architectures, data collection procedure, and policy objective.
Training uses 4,096 parallel environments.
Each policy update uses 1,024 replay windows of $32$ control steps, and policy optimization starts after 500 updates.
The policy is a four-layer MLP with hidden dimensions $2048$--$1024$--$512$--$256$ and SiLU activations, and the critic uses a $256$--$128$ MLP.
Both are optimized with Adam, and input features are normalized using running statistics.
Validation is performed every 1,000 updates, and the checkpoint with the highest validation success is used for evaluation.

\noindent\textbf{PPO}.~
We use the PPO implementation from SONIC~\cite{SONIC2026} as the zeroth-order baseline and adapt its environment interface to the same musculoskeletal tasks, observations, reward, and failure criterion.
Its training budget is matched to the differentiable-simulator baseline in GPU hours, and the checkpoint with the highest validation success is reported.

\noindent\textbf{SuperMimic}.~
We use a three-layer MLP with hidden width 2,048 as the learned dynamics model.
The model predicts normalized one-step state changes and the auxiliary quantities required by the tracking objective.
It is trained autoregressively from replay data, and the policy gradient is obtained by differentiating through $32$ imagined control steps.

\noindent\textbf{SuperMimic-Sobolev}.~
We augment the SuperMimic dynamics loss with Sobolev derivative supervision~\cite{czarnecki2017sobolev}.
The additional loss matches simulator and world-model derivatives with respect to both state and action through vector--Jacobian products along four output directions at 512 replay states per update.
All other dynamics-model and policy-training settings follow SuperMimic.

\noindent\textbf{SuperMimic-SAM}.~
We train the SuperMimic dynamics model with sharpness-aware minimization~\cite{foret2020sharpness} using $\rho=0.02$.
The remaining model architecture and policy optimization procedure follow SuperMimic.

\noindent\textbf{RWM}.~
We replace the SuperMimic MLP with the recurrent dynamics model of RWM~\cite{li2025robotic}.
The model uses a two-layer GRU with hidden width 1,024 and output heads of width 512.
A 32-step observed history initializes the recurrent state before eight autoregressive prediction steps.
Policy rollouts use the predicted mean dynamics.

\noindent\textbf{HumanoidNDM}.~
We implement the dynamics model of HumanoidNDM~\cite{gu2024humanoid} using a two-layer Transformer with four attention heads and token width 128.
The Transformer encodes the previous nine state--action pairs, and a three-layer MLP with hidden width 2,048 combines the history representation with the current state and action.
The output uses five linear prediction heads, whose mean is used during policy optimization.

\noindent\textbf{Differentiable Simulator}.~
The differentiable-simulator baseline removes the learned dynamics model and computes policy gradients through the MJX simulator.
The constraint solve is differentiated using the implicit-function formulation described in Appendix~\ref{app:simulation_adjoint}, following $\nabla$Mimic~\cite{lu2026nablamimic}.
Action adjoints are clipped to at most $\kappa=3$ times the batch median during the backward pass.
The same clipping is used by \name.
\noindent\textbf{\name}.~
\name uses the same simulator forward rollout and policy-training framework as the differentiable-simulator baseline.
The correction model $C_\phi$ contains three hidden layers with width 4,096 for MyoLegs and 8,192 for MyoFullBody, with layer normalization and SiLU activations.
It predicts the heading-aligned residual $\widehat{\Delta\mathbf{J}}_q$ and is trained online from simulator-derived residual labels collected from replay states.
We use 10 correction-model updates per policy update on MyoLegs and 30 on MyoFullBody, with batches of 2,048 residual samples.
The complete residual-learning objective is described in Eq~\ref{eq:complete_residual_loss}.

\noindent\textbf{Optimization Schedule}.~
All learning rates denote their initial values and follow cosine decay to $3\%$ of the initial value over the complete training run.
For MyoLegs, all first-order methods use a policy learning rate of $2\times10^{-4}$, and all learned-dynamics baselines use the same learning rate for their world models.
For MyoFullBody, we tune the initial learning rates for each class of methods to account for the increased control dimensionality.
The learned-dynamics baselines use a policy learning rate of $2\times10^{-4}$ and a world-model learning rate of $10^{-3}$, while the differentiable-simulator baseline and \name use a policy learning rate of $6\times10^{-4}$.
For both benchmarks, the critic and termination head use a learning rate of $2\times10^{-4}$, and the correction model $C_\phi$ in \name follows the policy learning rate.
Methods are trained for either 5,000 or 10,000 updates according to their convergence speed, with the additional computation reflected in the GPU hours reported in Table~\ref{tab:main_results}.

\noindent\textbf{Heading-aligned coordinate representation}.~
To remove variance to global horizontal translation and heading rotation, we express the residual Jacobian in a canonical heading-aligned coordinate system.
The root horizontal position is removed, and the root translation and velocity components are rotated by the inverse heading rotation.
Accordingly, the learned residual is represented in this canonical frame and transformed back to the simulator coordinates before being combined with $\mathbf{J}_{q}^{\mathrm{phy}}$.

\noindent\textbf{Data Split}.~
We split the motion data by motion type.
Running and the three left-turning motion types are held out entirely for testing.
For all remaining motion types, approximately $10\%$ of the clips from each type are assigned to the validation set, and the rest are used for training.
This gives 656/74/324 train/validation/test clips for MyoLegs and 600/69/284 for MyoFullBody.
Validation clips therefore contain the same motion types as the training set, while the test set evaluates generalization to unseen motion types.

\begin{table}[t]
    \centering
    \caption{Optimization settings for the first-order methods. All learning rates are initial values and decay to $3\%$ with a cosine schedule.}
    \label{tab:app_optimization}
    \setlength{\tabcolsep}{4pt}
    \small
    \begin{tabular}{lccc}
        \toprule
        Method & Policy LR & Model LR & Updates \\
        \midrule
        \multicolumn{4}{c}{\textbf{MyoLegs}} \\
        \midrule
        SuperMimic
        & $2{\times}10^{-4}$ & $2{\times}10^{-4}$ & 10k \\
        SuperMimic-Sobolev
        & $2{\times}10^{-4}$ & $2{\times}10^{-4}$ & 10k \\
        SuperMimic-SAM
        & $2{\times}10^{-4}$ & $2{\times}10^{-4}$ & 10k \\
        RWM
        & $2{\times}10^{-4}$ & $2{\times}10^{-4}$ & 5k \\
        HumanoidNDM
        & $2{\times}10^{-4}$ & $2{\times}10^{-4}$ & 10k \\
        Differentiable simulator
        & $2{\times}10^{-4}$ & -- & 5k \\
        \name
        & $2{\times}10^{-4}$ & -- & 5k \\
        \midrule
        \multicolumn{4}{c}{\textbf{MyoFullBody}} \\
        \midrule
        SuperMimic
        & $2{\times}10^{-4}$ & $1\times10^{-3}$ & 10k \\
        SuperMimic-Sobolev
        & $2{\times}10^{-4}$ & $1\times10^{-3}$ & 10k \\
        SuperMimic-SAM
        & $2{\times}10^{-4}$ & $1\times10^{-3}$ & 10k \\
        RWM
        & $2{\times}10^{-4}$ & $1\times10^{-3}$ & 10k \\
        HumanoidNDM
        & $2{\times}10^{-4}$ & $1\times10^{-3}$ & 10k \\
        Differentiable simulator
        & $6{\times}10^{-4}$ & -- & 5k \\
        \name
        & $6{\times}10^{-4}$ & -- & 5k \\
        \bottomrule
    \end{tabular}
\end{table}

\subsection{Residual Learning Objective and Hyperparameter Sensitivity}
\label{app:sensitivity}
\begin{figure}
    \centering
    \includegraphics[width=1\columnwidth]{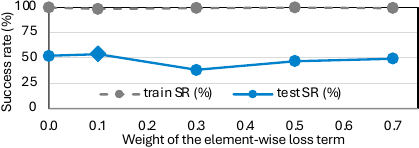}
    \caption{Sensitivity to the element-wise residual-loss weight on MyoLegs. A small weight preserves test performance, while larger weights place more emphasis on uniformly fitting $\Delta\mathbf{J}_q$ and reduce generalization.}
    \label{fig:weight_sweep}
\end{figure}
The correction model $C_{\phi}$ is trained with the adjoint-weighted objective in Eq.~\ref{eq:adjoint_weighted_loss} together with an element-wise residual loss,
\begin{equation}
\begin{aligned}
    \mathcal{L}_{C}
    &=
    \frac{\mathcal{L}_{\mathrm{adj}}}{s_{\mathrm{adj}}}
    +
    w_{\mathrm{elem}}
    \frac{\mathcal{L}_{\mathrm{elem}}}{s_{\mathrm{elem}}},
    \\
    \mathcal{L}_{\mathrm{elem}}
    &=
    \mathbb{E}
    \left[
        \operatorname{Huber}_{1}
        \left(
            \widehat{\Delta\mathbf{J}}_{q}
            -
            \Delta\mathbf{J}_{q}
        \right)
    \right].
\end{aligned}
\label{eq:complete_residual_loss}
\end{equation}
The element-wise residual error in $\mathcal{L}_{\mathrm{elem}}$ is computed after standardizing each residual entry, while $s_{\mathrm{adj}}$ and $s_{\mathrm{elem}}$ normalize the two loss terms to comparable scales.
The weight $w_{\mathrm{elem}}$ controls the contribution of uniform element-wise residual fitting and is the only additional hyperparameter introduced by \name; all remaining training settings follow SuperMimic.

Figure~\ref{fig:weight_sweep} evaluates the sensitivity to $w_{\mathrm{elem}}$.
A small element-wise weight maintains strong test performance, while larger weights generally reduce generalization despite consistently high training success.
As $w_{\mathrm{elem}}$ increases, the objective places greater emphasis on uniformly fitting $\Delta\mathbf{J}_{q}$ and correspondingly less emphasis on the adjoint-relevant directions prioritized by $\mathcal{L}_{\mathrm{adj}}$.
We therefore set $w_{\mathrm{elem}}=0.1$ for all experiments.

\subsection{Visualization}
\begin{figure*}
    \centering
    \includegraphics[width=1\textwidth]{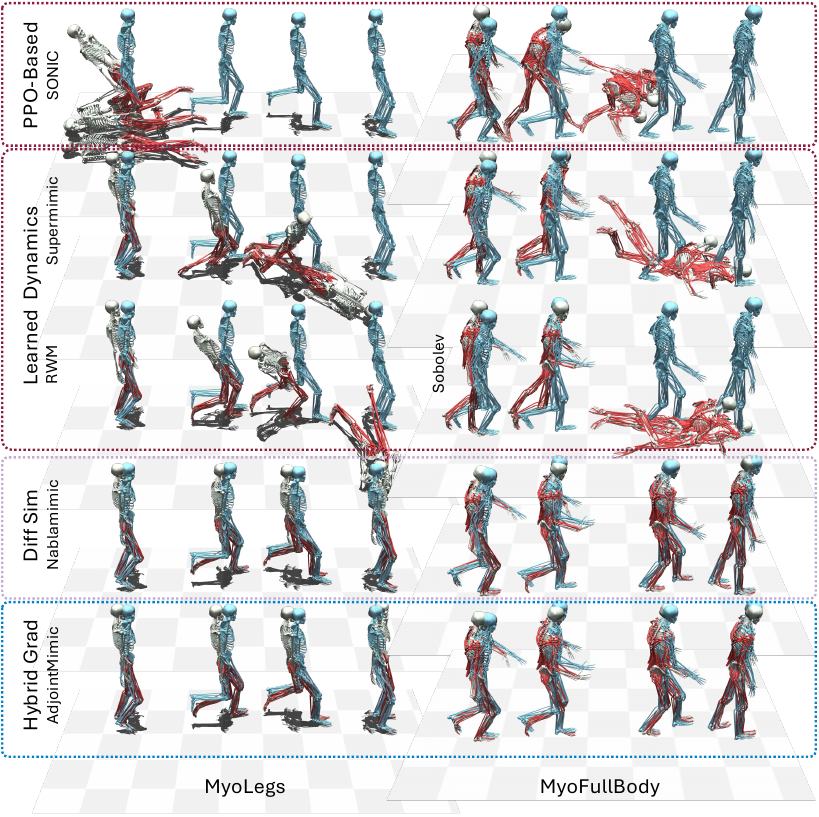}
    \caption{Visualization of generalization to running tasks on MyoLegs and MyoFullBody. In addition to SuperMimic, we show the best-performing learned-dynamics variant for each benchmark on the corresponding running test set. PPO-based SONIC and learned-dynamics methods fail to maintain stable tracking, while differentiable-simulator NablaMimic and \name successfully complete the running motion.}
    \label{fig:vis_run}
\end{figure*}
\begin{figure}
    \centering
    \includegraphics[width=1\columnwidth]{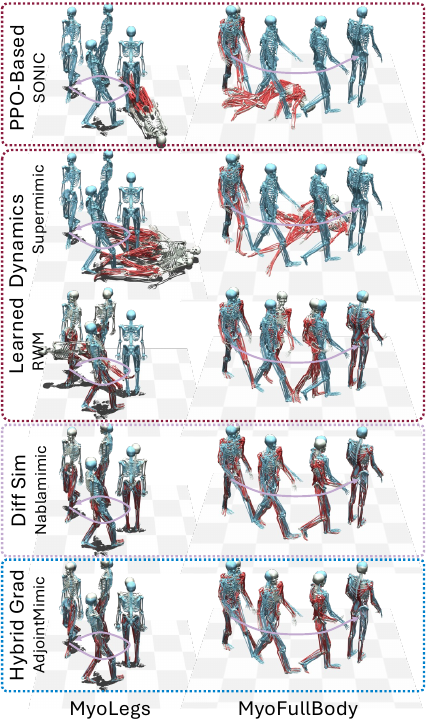}
    \caption{Visualization of generalization to turning tasks on MyoLegs and MyoFullBody. In addition to SuperMimic, we show the best-performing learned-dynamics variant for each benchmark on the corresponding turning test set. SONIC and the learned-dynamics methods lose balance or deviate from the reference motion, while NablaMimic and \name successfully track the turning motion to completion.}
    \label{fig:vis_turn}
\end{figure}

Figures~\ref{fig:vis_run} and~\ref{fig:vis_turn} provide qualitative comparisons on the held-out running and turning motions.
Alongside SuperMimic, we visualize the learned-dynamics variant with the highest test success rate for each benchmark and target motion.
Across both MyoLegs and MyoFullBody, SONIC and the learned-dynamics methods frequently lose balance or deviate from the reference motion, consistent with their lower success rates in Table~\ref{tab:main_results}.
In contrast, NablaMimic and \name maintain stable tracking on both motion types.

\end{document}